\documentclass{bmvc2k}
\usepackage{amssymb}
\usepackage{booktabs}
\usepackage{float}
\usepackage{subcaption} 
\usepackage{multirow}

\usepackage{xr}
\usepackage{cleveref}

\usepackage{svg}
\title{Robust Utility Networks Registration with Powerline Segmentation on Noisy Point Clouds}

\addauthor{Anuja Saini}{anuja.saini@aidash.com}{1}
\addauthor{Rishabh Jain}{rishabh.jain@aidash.com}{1}
\addauthor{Vishal Jain}{vishal@aidash.com}{2}

\addinstitution{
 AIDASH, Bangalore, India 
}
\addinstitution{
 AIDASH, Palo Alto, USA 
}

\runninghead{Saini, Jain, Jain}{Robust Utility Networks Registration}

\def\etal{\emph{et al}\bmvaOneDot}

\begin{document}

\maketitle

\begin{abstract}
Aerial LiDAR has become the standard sensor for surveying overhead utility networks, yet converting a survey into a structured per-conductor digital asset record remains largely manual and time consuming. We present an end-to-end framework that converts aerial LiDAR surveys - raw or pre-classified - into structured, per-pole and per-conductor digital utility asset records. Network topology is reconstructed in a single forward pass by a dual-head ResUNet-FPN over four rasterised DSM channels - two class-dependent and two class-agnostic - regularised by \emph{ClassificationChannelDropout}, a semantically structured masking scheme that forces the encoder to commit to the classification-invariant pathway and lifts pole detection by $+7.1$\% (vs.\ the
same model without the mask) on degraded inputs  at no measurable cost on clean ones. For each reconstructed span, individual conductors are recovered by combining a PointNet-style learned segmenter trained entirely on synthetic spans with a training-free geometric pipeline (PCA alignment, catenary straightening, HDBSCAN), routed by a mixture-of-experts gate. Continuous catenary fits over the resulting per-point assignments makes it feasible to extract endpoint heights, sag, clearance, length and inter-wire spacing as one-line queries. Across aerial LiDAR corpora spanning $0.4$--$193$\,pts/m$^2$ and clean-to-degraded classification, the system delivers $P_{\text{Det}}\!\ge\!0.91$ (Pole detection IOU) and $W_{\text{CLD}}\!\ge\!0.92$ (Wire detection score) on topology, $99.8\%$ per-point precision on conductor assignment under consensus gating, and $12$--$18$\,cm MAE on endpoint and sag attributes.
\end{abstract}

\section{Introduction}
\label{sec:intro}
Accurate digital records of overhead power-distribution networks are fundamental to asset inventory, vegetation management, and engineering analysis. The target representation is a network graph in which poles are the
nodes and wire spans the edges, augmented by a continuous model of each individual conductor. Resolving conductors at this granularity is essential, since the principal downstream tasks - sag estimation, vegetation-clearance
analysis, and asset inventorying, all depend on per-conductor attributes such as sag, attachment height, and ground clearance read from the fitted
models.

Aerial LiDAR captures these corridors as dense 3D point clouds, yet recovering a structured network from them remains challenging. Surveys may arrive pre-classified or entirely unlabelled, so the system must handle both. It must then reconstruct the network topology, disambiguate the individual conductors within each span, despite catenary sag and widely varying point density and fit continuous models that expose each conductor's engineering attributes. As these stages are sequentially dependent, an early error propagates downstream and degrades the final asset record.

We present an end-to-end system that turns an aerial LiDAR scan into a structured, per-wire asset record. If the scan is unlabelled, an optional first step labels each point as pole, wire, or background. The labelled points are
then converted into a multi-channel grid image (a DSM), from which a single pass extracts the network graph of poles and spans, where a span is the set of
wires running between two neighbouring poles. For each span, the system gathers the conductor points that fall in the corridor between its two poles and splits
that bundle into separate wires using two experts, one learned and one rule-based. Finally, a catenary curve is fitted to each separated wire and its metadata is read off. In this way the graph identifies where the spans are,
each span supplies its wire bundle to the separation stage, and the fitted curves yield the final per-wire details.

Our contributions are:
\begin{enumerate}
\item A dual-head ResUNet-FPN that builds the pole-and-span graph in a single forward pass from four-channel DSM rasters, removing the pole-then-wire recall bottleneck of step-by-step heuristic pipelines.
\item \emph{ClassificationChannelDropout}, a regulariser that separates topology recovery from the quality of the input labels, improving pole and wire detection on poorly labelled scans at no measurable cost on clean ones.
\item A per-span wire-separation stage: a synthetic-only learned segmenter and a training-free geometric pipeline, with a gate that selects whichever expert fits each case.
\item An end-to-end evaluation across aerial LiDAR corpora, from $0.4$ to $193$pts/m$^2$ and from clean to poorly labelled.
\end{enumerate}

\section{Related Work}
\label{sec:related_work}

Extraction of utility poles and overhead power lines from LiDAR
point clouds has been studied across airborne (ALS), mobile
(MLS/MTLS), and terrestrial (TLS) platforms. Many approaches combine
corridor selection, geometric filtering, and rule-based processing
to isolate pole-like and wire-like structures from surrounding
clutter~\cite{Shokri2019,Gaha2021,LEHTOMAKI2019102802}. Despite this
progress, robustness remains limited under vegetation occlusion,
uneven point density, sparse or intermittent wire returns, and
varying acquisition geometry~\cite{Shen2024Review}.

Pole detection is typically formulated as extracting pole-shaped
objects~\cite{Shokri2025,Popovic2017}, with transmission pylons
further reconstructed by fitting abstract template structures to the
segmented points~\cite{rs11131579}. While effective for isolated
poles, these methods can produce false positives in dense urban or
roadside scenes where trees, signs, or building edges exhibit
similar vertical structure~\cite{Gaha2021}.

Network topology reconstruction from LiDAR relies on continuity cues
and elevation consistency within predefined pole-to-pole corridors.
Existing approaches model individual wires or wire bundles using
curve fitting, local smoothness constraints, or parametric
representations of linear or catenary structures, and infer
connectivity by linking nearby poles based on distance and angular
heuristics, validated through corridor-based wire
evidence~\cite{Munir2019,Shokri2019,Popovic2017}. While
computationally efficient, this heuristic formulation degrades under
sparse, fragmented, or missing wire observations and is particularly
prone to misconnections in dense layouts and at
junctions~\cite{Shen2024Review}. Robustness to imperfect semantic
inputs is also critical in practical LiDAR pipelines, since every
step above implicitly assumes a clean upstream point classification.

A growing body of work applies point-cloud deep learning to power
corridors. Wang \etal~\cite{EMpowernet} augment a point-transformer
backbone with elevation-distribution and multi-resolution modules
tailored to powerline corridors, improving robustness to occlusion
and density variation, while Bi and Liu~\cite{uav_based} couple a
learned segmenter on UAV LiDAR with a downstream fault-localisation
head for autonomous inspection. These methods inherit the strengths
of modern 3D backbones but typically operate at a single density
regime, depend on a clean upstream class label, and emit per-point
labels rather than the structured per-conductor records required by
an inspection pipeline -- leaving the joint, classification-robust
reconstruction of poles, conductors and corridor topology, flagged
as the principal open problem by Shen \etal~\cite{Shen2024Review},
unresolved.

\section{Method}
\label{sec:method}

\begin{figure*}[ht]
\centering
\includegraphics[width=1\linewidth]{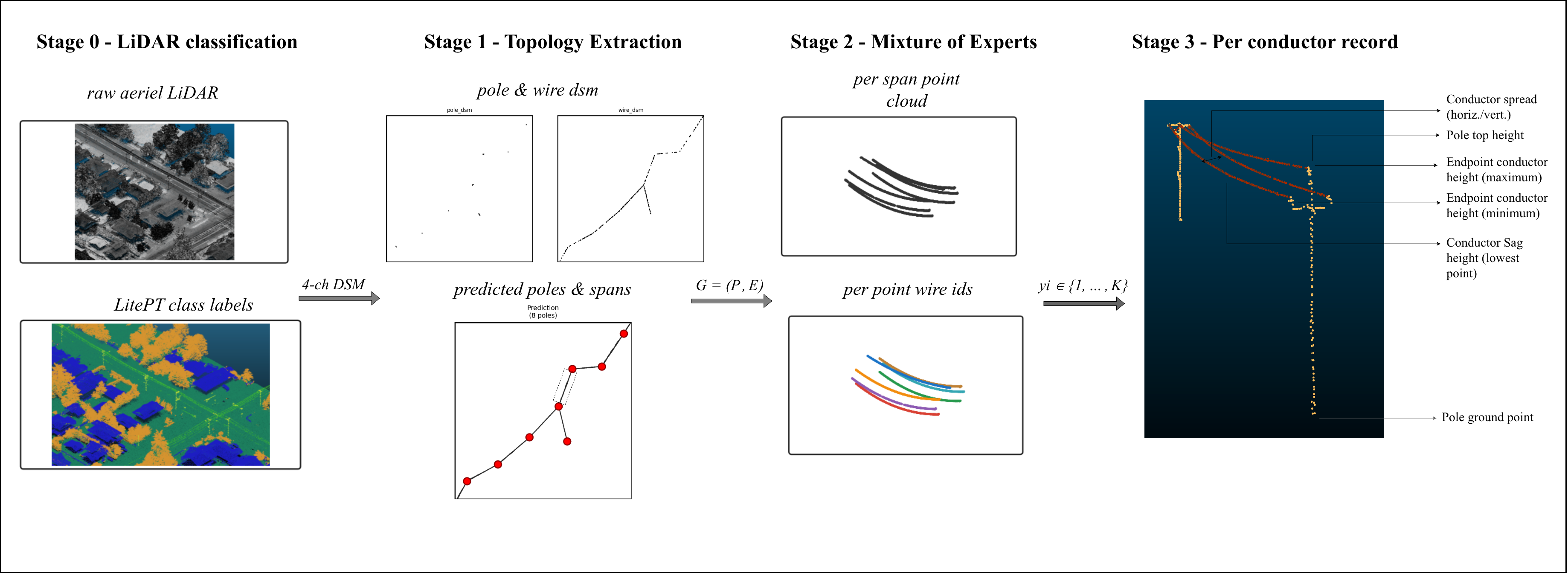}

\caption{\textbf{End-to-end pipeline.} 
\emph{Stage~0:} point-cloud classification into \{pole, wire, ground, vegetation, other\}. \emph{Stage~1:} Pole and wire Top-down images lead to joint pole and wire prediction. All wires between a pole pair are cropped (as shown in the dashed box). \emph{Stage~2:} this bundled collection is separated into individual wires via learned/geometric expert. \emph{Stage~3:} a catenary is fitted to every separated conductor, yielding the per-conductor metadata shown on the right
}
\label{fig:pipeline}
\end{figure*}

The framework consumes tiled aerial LiDAR and produces a structured per-conductor asset record end-to-end (Figure~\ref{fig:pipeline}), organised in four stages: point classification (Section~\ref{sec:cls}), topology extraction of poles and spans (Section~\ref{sec:topology}), per-span wire separation (Section~\ref{sec:individual}), and per-conductor catenary fitting with metadata extraction (Section~\ref{sec:metadata}).

\subsection{Stage~0: LiDAR Semantic Segmentation}
\label{sec:cls}

Stage~0 assigns each LiDAR return one of five classes: {pole, wire, ground, vegetation, other}. Pre-classified acquisitions bypass this stage, while raw acquisitions are processed using a LitePT~\cite{Yue2026LitePT} sparse-attention U-Net trained on DALES~\cite{Varney2020DALES}. The architecture combines sparse convolutions at fine scales with serialised self-attention at coarse scales, enabling large receptive fields over sparse aerial LiDAR. 
Input features include coordinates, intensity, height-above-ground, and local eigenvalue-based descriptors (linearity, planarity, scattering), which help distinguish utility structures from surrounding terrain. Training uses class-weighted cross-entropy ($w_{\text{pole}}{=}8$, $w_{\text{wire}}{=}10$), Lov\'asz-softmax~\cite{berman2018lovaszsoftmaxlosstractablesurrogate}, and utility-tile oversampling to address severe class imbalance.

%------------------
\subsection{Stage~1: Network Topology Extraction}
\label{sec:topology}

Stage~1 reconstructs the network topology graph (poles as nodes, spans as edges) from the classified point cloud. Each tile is rasterised into a four-channel DSM (Section~\ref{sec:input}): two channels derived from class labels, two class-agnostic. A dual-head ResUNet-FPN (Section~\ref{sec:arch}) predicts pole keypoints and wire centrelines jointly. ClassificationChannelDropout (Section~\ref{sec:ccdrop}) forces the network to remain accurate when class-derived channels are unreliable, decoupling topology extraction from upstream classification quality.

\subsubsection{Input Representation}
\label{sec:input}

\begin{figure*}[ht]
\centering
\hspace{0.08\textwidth}
\begin{minipage}[c]{0.43\textwidth}
\centering
\includegraphics[width=\textwidth]{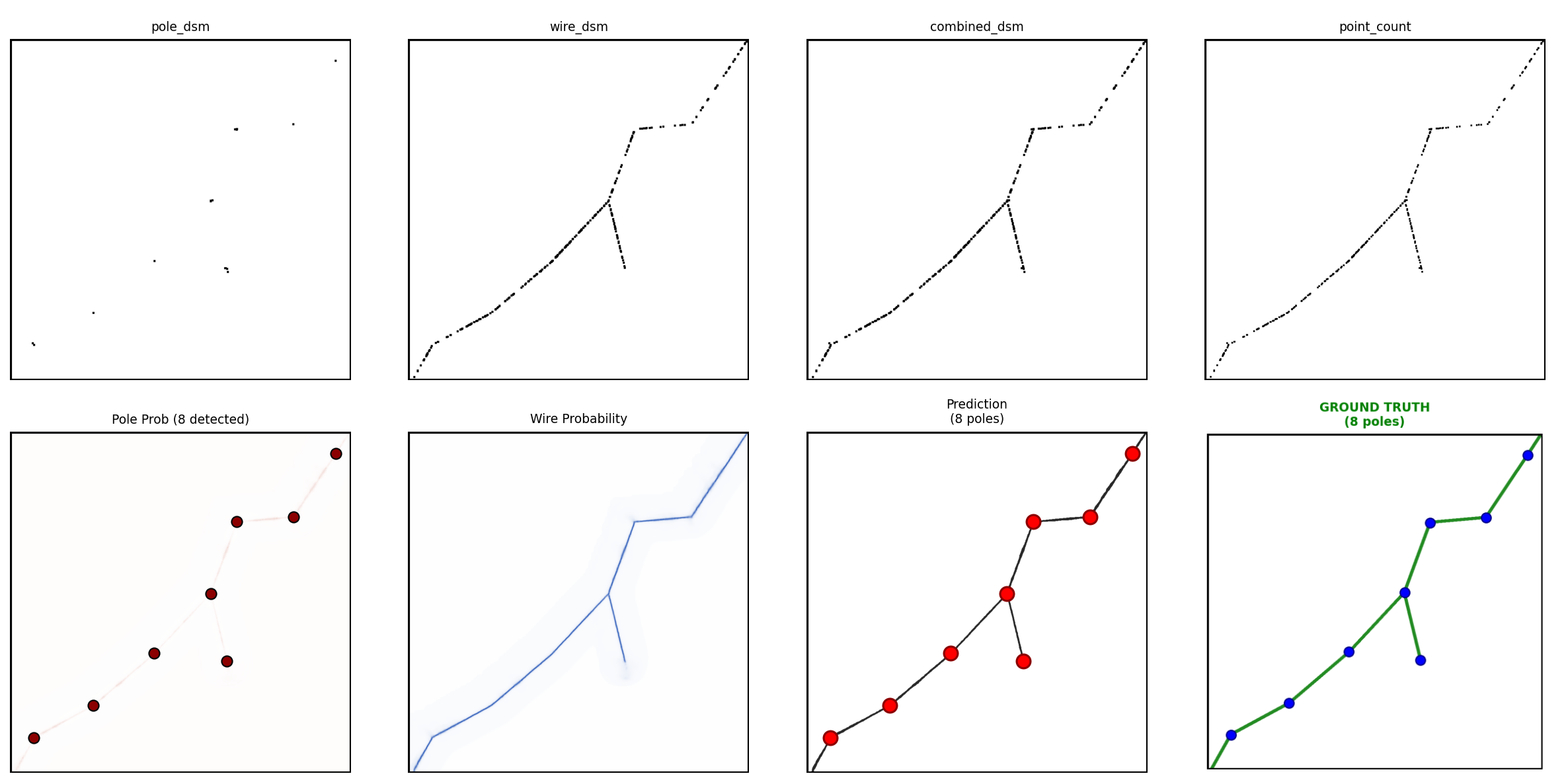}
{\scriptsize (a)}
\end{minipage}
\hspace{0.08\textwidth}
\begin{minipage}[c]{0.27\textwidth}
\centering
\includegraphics[width= 0.93\textwidth]{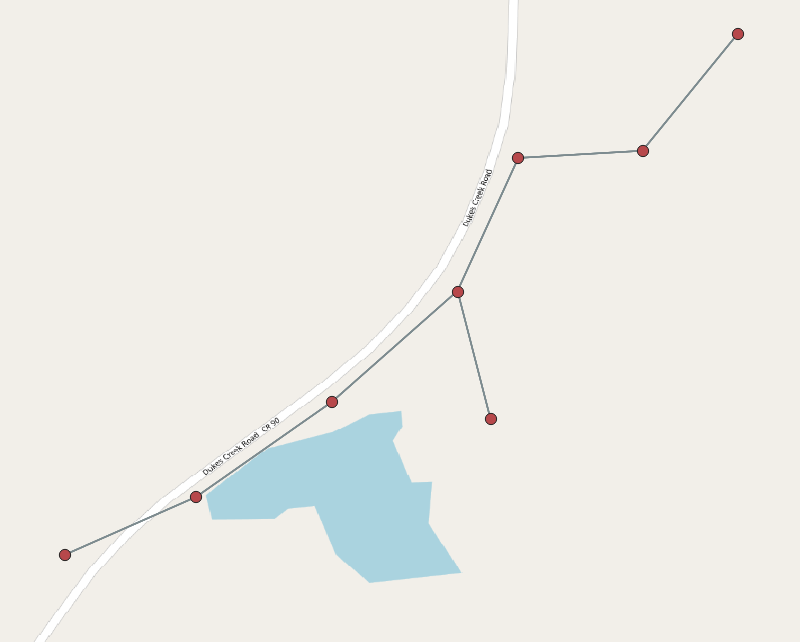}
{\scriptsize (b)}
\end{minipage}
\hfill\null
\caption{\textbf{Sample tile with topology output.}
(a)~Top: 4-channel input; bottom: pole/wire predictions and ground truth.
(b)~Post-processed topology: pole heatmap $\to$ peaks $\to$ deduplicated poles;
wire heatmap $\to$ skeleton $\to$ graph (poles as nodes, wire segments as edges).}
\label{fig:good_data_res}
\end{figure*}

Each tile is rasterized at $0.5$\,m/px (distribution network) or $1.0$\,m/px (transmission network) and processed in non-overlapping $256{\times}256$ patches. Let $C(p)$ and $z(p)$ denote the class and elevation of point $p$, and $\Omega_{ij}$ the planar cell at pixel $(i,j)$. The four channels are
\begin{equation}
I_k(i,j) = \begin{cases}
\displaystyle\max_{p\in\Omega_{ij},\,C(p)\in S_k} z(p) & k\in\{0,1,2\}, \\[2pt]
\log\!\bigl(1+|\Omega_{ij}|\bigr)\big/Z_{\max} & k=3,
\end{cases}
\label{eq:channels}
\end{equation}
with $S_0=\{\text{pole}\}$, $S_1=\{\text{wire}\}$, $S_2=\{\text{pole},\text{wire}\}$,
and empty cells set to zero. For channel~3, $|\Omega_{ij}|$ counts the points in
cell $\Omega_{ij}$ with $C(p)\in\{\text{pole},\text{wire}\}$. We refer to $\{I_0,I_1\}$ as \emph{class-dependent} and $\{I_2,I_3\}$ as \emph{class-agnostic} channels (Figure~\ref{fig:good_data_res}(a)). The combined-class DSM $I_2$ is invariant to pole/wire classification error-the dominant LiDAR classification error-since the union of the two classes is unchanged; $I_3$ depends on no class label at all. This asymmetry is exploited by the regularizer of Section~\ref{sec:ccdrop}.

% changed the size from 0.45 to 0.4 and 0.94 to 0.9

\subsubsection{Architecture}
\label{sec:arch}

\begin{figure}[ht]
\centering
\includegraphics[width=0.8\columnwidth]{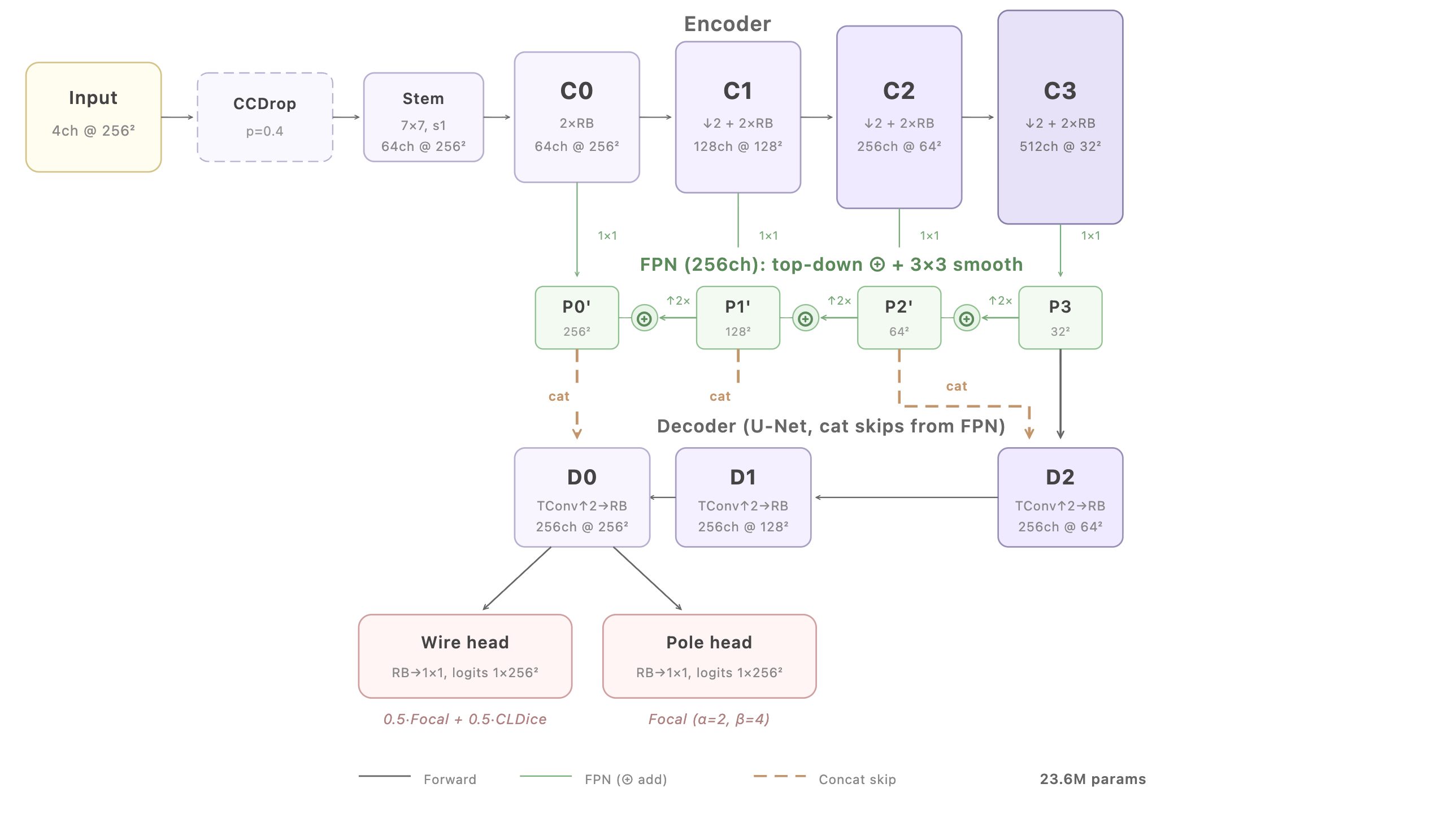}
\caption{\textbf{Dual-head ResUNet-FPN} with a shared encoder, FPN, and decoder feeding separate pole and wire heads.}
\label{fig:architecture}
\end{figure}

We adopt a dual-head ResUNet-FPN (Figure~\ref{fig:architecture}) with a four-stage encoder ($64\!\rightarrow\!128\!\rightarrow\!256\!\rightarrow\!512$ channels), an FPN with 256-channel laterals, and a three-stage transposed-convolution decoder. Two heads branch from the final decoder: a pole keypoint head and a wire centreline head, both $\text{ResBlock}(256\!\rightarrow\!128)\!\rightarrow\!\text{Conv}_{1\times1}(128\!\rightarrow\!1)$ with sigmoid output. The shared encoder enables mutual context: pole predictions disambiguate weak wire endpoints and vice versa. Total: 23.6M parameters; the 4-channel stem adds 6.3K weights over a 2-channel variant.

\subsubsection{ClassificationChannelDropout}
\label{sec:ccdrop}
We exploit this with a structured regulariser. Given a four-channel input
tile $x \in \mathbb{R}^{4\times H\times W}$ (the DSM channels of
Eq.~\ref{eq:channels}), with probability $p{=}0.4$ per sample we form the
masked input $x'$:
\begin{equation}
x'_c = \begin{cases}
0    & c \in \{0,1\}, \\
x_c  & c \in \{2,3\},
\end{cases}
\label{eq:ccdrop}
\end{equation}

The zeroing is \emph{joint} (both class-dependent channels dropped together), matching the dominant failure mode where a mislabeled pole moves signal between Ch\,0 and Ch\,1 simultaneously. The class-agnostic channels are \emph{never} dropped - they are the fallback the encoder must learn to use. At inference all four channels are active; the encoder weights both pathways implicitly as a function of input quality. We quantify the effect in Section~\ref{sec:abl_channels}.

\subsubsection{Loss functions}
\label{sec:loss}
The total loss is $\mathcal{L} = \mathcal{L}_{\text{pole}} + \mathcal{L}_{\text{wire}}$ (equal weighting). The pole branch uses the CenterNet focal heatmap loss~\cite{Zhou2019CenterNet,Lin2017Focal}:
\begin{equation}
\mathcal{L}_{\text{pole}} = -\frac{1}{N}\!\sum_{ij}\!\begin{cases}
(1-\hat{p}_{ij})^{\alpha}\log\hat{p}_{ij} & y_{ij}\ge 0.85,\\[2pt]
(1-y_{ij})^{\beta}\hat{p}_{ij}^{\alpha}\log(1-\hat{p}_{ij}) & \text{otherwise},
\end{cases}
\label{eq:focal}
\end{equation}
with predicted pole probability $\hat{p}_{ij}{=}\hat{y}_{\text{pole}}(i,j)$, ground-truth Gaussian target $y_{ij}{\in}[0,1]$ (Section~\ref{sec:targets}), $\alpha{=}2$, $\beta{=}4$, and $N$ the number of peak pixels. The wire branch combines this focal term with CLDice~\cite{Shit2021CLDice}:
\begin{equation}
\mathcal{L}_{\text{wire}} = \tfrac{1}{2}\mathcal{L}_{\text{focal}}(\hat{y}_\text{w},y_\text{w}) + \tfrac{1}{2}\bigl(1 - \tfrac{2\, T_p\, T_s}{T_p+T_s}\bigr),
\label{eq:wire}
\end{equation}
where $T_p {=} \frac{|\text{Skel}(\hat{y}_\text{w})\odot y_\text{w}|}{|\text{Skel}(\hat{y}_\text{w})|}$ and $T_s {=} \frac{|\text{Skel}(y_\text{w})\odot \hat{y}_\text{w}|}{|\text{Skel}(y_\text{w})|}$ are topological precision and sensitivity over the differentiable soft-skeleton $\text{Skel}(\cdot)$. CLDice penalises breaks a pixel-overlap loss ignores: a 3\,px gap in a 200\,px wire costs $<$2\% focal loss but splits the skeleton, sharply penalising $T_s$.

\subsubsection{Target Generation}
\label{sec:targets}
Pole targets are isotropic Gaussian heatmaps $y(x)=\exp(-\|x-x_0\|^2/2\sigma^2)$ stamped at each pole component's centroid ($\sigma{=}2$\,px DX, $3$\,px TX); multi-leg towers are merged within $8$\,m beforehand so each tower yields one peak. Wire targets skeletonise the binary wire label, convolve with an isotropic Gaussian ($\sigma{=}1.5$/$2$\,px), and clip to $[0,1]$. Both are shown in the bottom row of Figure~\ref{fig:good_data_res}(a).

% ADDED MULTIPLE TILE THING HERE 
\subsubsection{Inference}
\label{sec:inference}
Pole peaks are extracted via $3{\times}3$ max-pool NMS at $\tau_p{=}0.25$, deduplicated within an acquisition-specific radius (2\,m DX, 5--8\,m TX), and refined to sub-pixel coordinates by local centroid. Wire heatmaps are thresholded at $\tau_w{=}0.20$, skeletonised, and short fragments pruned; both thresholds are lowered for sparse acquisitions whose weaker responses would otherwise be missed. Assembly is global, not per-tile: peaks from all tiles are pooled into one shared frame, and each pole-pair candidate is verified by a single corridor over the wire heatmap, collecting evidence from every tile it crosses. A span crossing several tiles is thus one edge identified by its pole pair, not fragments to be stitched, linked to its two nearest poles (Figure~\ref{fig:good_data_res}(b)). All thresholds and radii are set on validation and fixed for test.

\subsection{Stage~2: Individual Wire Modelling}
\label{sec:individual}

% OLDER ONE 
Given a per-span point cloud $P=\{p_i\}_{i=1}^{N}$ from the topology graph of Section~\ref{sec:inference}, the goal is to assign each point a wire identifier $y_i \in \{1,\dots,K\}$, where $K$ is unknown (wire count). The task is challenging due to varying topologies ($K \in \{2,\dots,8\}$), highly variable point densities, and catenary sag that breaks naive Euclidean clustering. We address this using two complementary experts: a learned separator trained on synthetic data and a training-free geometric pipeline, combined through a mixture-of-experts gate.

\begin{figure*}[ht]
\centering
\includegraphics[width=0.8\linewidth]{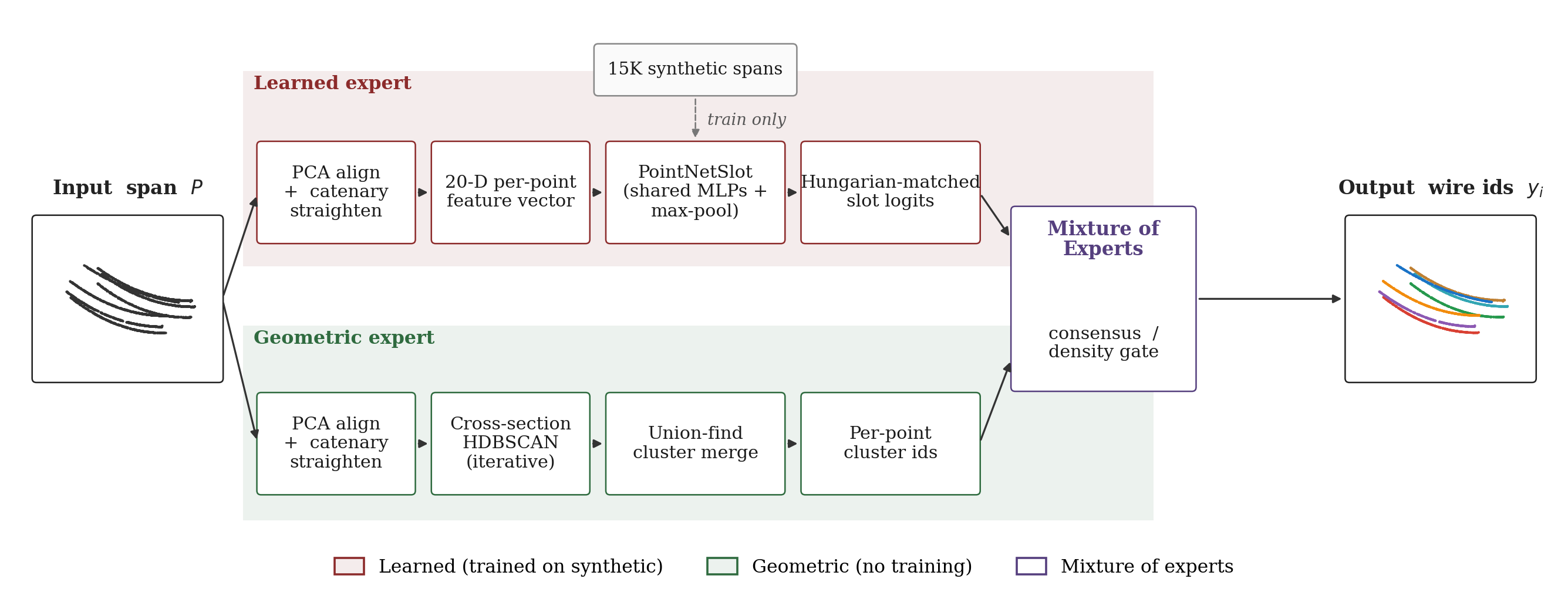}
% {images/wire_diagram.drawio.png}

\caption{\textbf{Individual wire modelling.} Learned expert (top). Geometric expert (bottom). Mixture-of-experts gate produces final wire IDs.}
\label{fig:individual_pipeline}
\end{figure*}

\subsubsection{Synthetic Data Generation}
\label{sec:synth}

The learned expert is trained entirely on procedurally generated spans with noise-free conductor labels. Per-conductor statistics (offsets, sag, noise, density) are estimated from auxiliary single-conductor LAS files across seven tower archetypes spanning horizontal, vertical, delta and double-circuit layouts. Each synthetic span is generated by sampling a tower type, span length and conductor configuration, instantiating catenaries with layout-specific sag, rasterising at a sampled density, and adding Gaussian noise and optional differential-sag or ice-loading augmentations. We generate $15{,}000$ spans with $K \in \{2,\dots,8\}$, lengths in $[94,\,1{,}051]$\,m and densities in $[0.1,\,193]$\,pts/m$^2$, intentionally broader than the evaluation distribution.

\subsubsection{Learned Wire Separator}
\label{sec:learned_separator}

We formulate wire assignment as a permutation-equivariant segmentation problem. Each span is aligned to a local $(s,n,z)$ frame using PCA, where $s$ denotes the span direction, $n$ the lateral cross-span direction, and $z$ the vertical axis. A degree-$2$ polynomial combining all the conductors is created and subtracted from each conductor. This converts curved conductors into an approximately parallel bundle.

Each point is represented by a $20$-D descriptor comprising: (i)~normalised $(s,n,z')$ coordinates; (ii)~local covariance eigenvalues encoding linearity and scattering; and (iii)~inter-wire context features including multi-scale vertical gaps and local cross-section ranks. Features are standardised per span.

A PointNet-style backbone~\cite{Qi2017PointNetPP} maps the descriptors to $M=12$ fixed wire slots, $f_\theta:\mathbb{R}^{N\times 20}\rightarrow\mathbb{R}^{N\times M}$. Using more slots than the maximum conductor count ($K_{\max}=8$) allows a single model to handle all topologies.

Because slot identities are permutation-invariant, training uses Hungarian-matched cross-entropy~\cite{Kuhn1955Hungarian}:
\begin{equation}
\mathcal{L}_{\text{slot}}
=
-\sum_{i=1}^{N}
w_{y_i^*}
\log
\mathrm{softmax}\!\bigl(f_\theta(P)_i\bigr)_{\pi^\star(y_i^*)},
\label{eq:hungarian}
\end{equation}
where $\pi^\star$ is the optimal slot assignment and $w_{y_i^*}$ inverse-frequency class weights. Optimisation uses AdamW~\cite{Loshchilov2019AdamW}, cosine annealing~\cite{Loshchilov2017SGDR}, mixed precision~\cite{Micikevicius2018Mixed}, and early stopping.

\subsubsection{Geometric Wire Separator}
\label{sec:geom_separator}

The geometric expert exploits two priors: conductors approximately follow catenary curves along the span axis, and distinct conductors are separable in the orthogonal cross-section plane. The pipeline has three stages: \emph{straighten}, \emph{cluster}, \emph{merge}.

\textbf{Straighten} - Points are aligned to the $(s,n,z)$ frame and straightened by the dominant degree-$2$ sag polynomial, producing approximately parallel conductors.

\textbf{Cluster} - Straightened points are projected onto the $(n,z')$ cross-section plane and clustered with HDBSCAN~\cite{Campello2015HDBSCAN} (parameters: minimum cluster size, minimum samples, cluster-selection radius). HDBSCAN is preferred over $k$-means and DBSCAN~\cite{Ester1996DBSCAN} since the conductor count is unknown, densities vary strongly along the span, and noise is handled explicitly. Residual per-conductor sag is corrected iteratively by local polynomial refitting and re-clustering.

\textbf{Merge} - Over-segmented clusters are merged by union-find: two clusters $C_a$, $C_b$ merge when their cross-section centroids satisfy $\|\bar{(n,z')}_a - \bar{(n,z')}_b\|_2 < d_{\text{merge}}$ and their along-span supports are complementary, indicating disconnected segments of one conductor.

\subsubsection{Mixture of Experts}
\label{sec:moe}

The experts fail on complementary regimes: the geometric pipeline struggles on sparse, high-wire-count spans, while the learned model degrades on dense, high-sag double-circuit scenes. We therefore combine them using two gating strategies. \emph{Consensus gating} retains predictions only when both experts agree after Hungarian alignment, improving precision at the cost of roughly $20$\% recall. \emph{Density-aware gating} instead routes spans using along-span density $\rho$ (PPM): dense spans ($\rho \geq 8$\,PPM) use the geometric expert, while sparse spans ($\rho < 8$\,PPM) use the learned expert.

%------------------
\subsection{Stage~3: Per-Wire Metadata Extraction}
\label{sec:metadata}

\begin{figure*}[ht]
\centering
\includegraphics[width=0.75\linewidth]{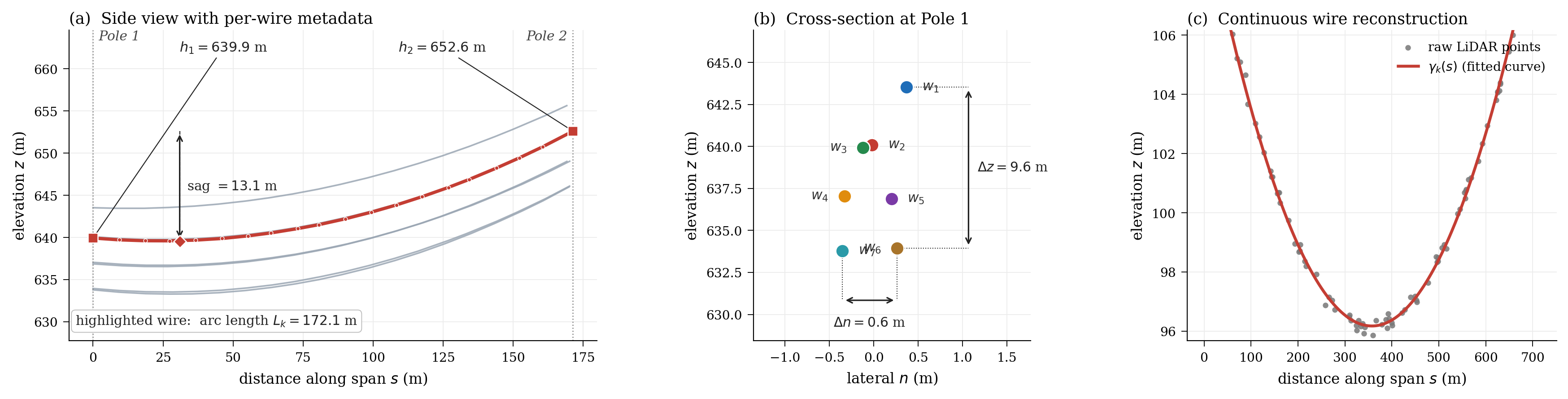}
\caption{\textbf{Per-wire metadata.}
(a)~Fitted catenaries with endpoint heights, sag and arc length.
(b)~Cross-section spacings ($\Delta n$, $\Delta z$) at pole.
(c)~Raw returns (grey) vs fitted curve $\gamma_k(s)$ (red) interpolating across drop-outs.}
\label{fig:metadata}
\end{figure*}

Stage~3 lifts bundle-level metadata to individual conductors using the per-point wire ids $y_i \in \{1,\dots,K\}$ from Stage~2. The span point set decomposes into $K$ disjoint per-conductor sets $\{P_k\}_{k=1}^{K}$, making conductor-level reasoning well-posed.

\subsubsection{Continuous Wire Reconstruction}
\label{sec:metadata_recon}

For each conductor $k$, we project $P_k$ onto the span-aligned axis $s$, fit a degree-2 polynomial $\hat{z}_k(s)$ to the vertical profile and a low-order spline $\hat{n}_k(s)$ to the lateral profile, yielding a parametric curve $\boldsymbol{\gamma}_k(s) = (s,\,\hat{n}_k(s),\,\hat{z}_k(s))$. This continuous representation interpolates across LiDAR drop-outs and can be evaluated at any position between the two poles (Figure~\ref{fig:metadata}~(c)).

\subsubsection{Per-Wire and Pole-Level Attributes}

From the per-conductor point sets $\{P_k\}$ and curves $\{\boldsymbol{\gamma}_k\}$, we extract per-wire attributes: endpoint coordinates (percentile-based 3D positions at each pole), sag depth and location, mid-span ground clearance, arc length, inter-wire lateral and vertical spacings (at poles, midspan, or as a function of $s$), and bearing. At each tower we add pole-level attributes: conductor count, vertical span, lateral bundle spread, and inferred attachment pattern (horizontal, vertical, delta or double-circuit). Since every conductor exists as both a labelled set $P_k$ and a continuous curve $\boldsymbol{\gamma}_k(s)$, further attributes (e.g.\ vegetation encroachment, splice detection, design-catenary deviation) reduce to queries against this representation without revisiting earlier stages.

\section{Experiments}
\label{sec:experiments}

\subsection{Datasets}
\label{sec:datasets}

We evaluate on public aerial LiDAR benchmarks, a synthetic corpus, and two proprietary datasets spanning the density range of typical utility surveys (Table~\ref{tab:datasets}). 

The synthetic corpus (Section~\ref{sec:synth}) trains the learned wire separator exclusively. A bad classification (\emph{Bad-Cls}) variant injects controlled pole/wire classification noise to test robustness to upstream errors. Proprietary datasets are used only for geographically held-out evaluation at high and low-density regimes.

\begin{table}[ht]
\centering
\caption{\textbf{Dataset summary.} Public benchmarks, synthetic corpus, and proprietary acquisitions covering high and low-PPM regimes. Src.: public/generated/proprietary. Type: DX/TX (distribution/transmission). PPM: along-span pulses per metre.} 

\label{tab:datasets}
\footnotesize
\setlength{\tabcolsep}{3pt}
\begin{tabular}{@{}llcrcl@{}}
\toprule
Dataset & Src. & Type & T/S & PPM & Purpose \\
\midrule
DALES~\cite{Varney2020DALES}        & Public  & DX/TX & 40    & $20$--$60$    & Train/eval \\
USGS~3DEP~\cite{USGS3DEP}           & Public  & DX/TX & 19    & $0.4$--$1.7$  & Sparse Data \\
Toronto~3D~\cite{Tan2020Toronto3D}  & Public  & DX/TX    & 4     & $12$--$36$    & Urban circuits \\
Synthetic                           & Generated  & mixed & $15$k & $0.1$--$193$  & Synthetic-only/ classification corruption \\
Data 1                              & Proprietary & DX    & 70    & $20$--$184$  & Dense eval \\
Data 2                              & Proprietary & DX/TX & 400   & $3$--$5$      & Low-density eval \\
\bottomrule
\end{tabular}
\end{table}

\subsection{Metrics}
\label{sec:metrics}

\textbf{Pole detection} - A predicted pole is a true positive if its nearest GT pole lies within $r{=}5$\,px. We report detection rate $P_{\text{Det}}{=}\text{TP}/(\text{TP}{+}\text{FN})$, false-positive ratio $P_{\text{FP}}{=}\text{FP}/(\text{TP}{+}\text{FP})$, and mean Euclidean localisation error $P_{\text{Loc}}$.

\textbf{Wire centrelines} - We report pixel F1 $W_{F1}$ and topology-aware CLDice~\cite{Shit2021CLDice}, $W_{\text{CLD}} = 2T_pT_s/(T_p{+}T_s)$, where $T_p$ and $T_s$ are skeleton-overlap precision and sensitivity. Model selection uses the equally-weighted composite of $P_{\text{Det}}$, $1{-}P_{\text{FP}}$, $1{-}P_{\text{Loc}}/r$, $W_{F1}$, $W_{\text{CLD}}$.

\textbf{Individual wire modelling} - Wire IDs are unordered, so accuracy is
computed under the optimal assignment $\pi^\star$ over all permutations
$\Pi_K$ of the $K$ ids:
$\text{Acc} = \tfrac{1}{N}\sum_{i} \mathbb{1}[\pi^\star(\hat{y}_i){=}y_i]$,
where $\hat{y}_i$ and $y_i$ are the predicted and ground-truth wire id of
point $i$ and $N$ is the number of points. We report point-weighted and
per-scene means, plus precision/recall for the MoE gate.

%------------------

\subsection{Results}
\label{sec:core_results}

\subsubsection{LiDAR Semantic Segmentation}
\label{sec:cls_results}

We use LitePT~\cite{Yue2026LitePT} trained on DALES~\cite{Varney2020DALES} and evaluate on the official validation split (Table~\ref{tab:cls}). The model achieves mIoU\,=\,0.868 and mAcc\,=\,0.914. Poles remain the most challenging class (IoU\,=\,0.625) due to sparse sampling and visual overlap with vegetation and building edges.

\begin{table}[ht]
\centering
\caption{\textbf{Point cloud classification on DALES.} LitePT trained on the DALES data}
\label{tab:cls}
\small
\begin{tabular}{@{}lcc@{}}
\toprule
Class & IoU & Accuracy \\
\midrule
Ground       & 0.964 & 0.987 \\
Vegetation   & 0.906 & 0.943 \\
Poles        & 0.625 & 0.725 \\
Wires        & 0.917 & 0.955 \\
Others       & 0.927 & 0.960 \\
\midrule
\textbf{Mean (mIoU / mAcc)} & \textbf{0.868} & \textbf{0.914} \\
\bottomrule
\end{tabular}
\end{table}
\subsubsection{Topology}
\label{sec:topo_results} We train three configurations: A (2-channel baseline), B (4-channel, no dropout), and C (4-channel + CCDrop). B and C are identical except \texttt{cls\_channel\_drop\_p} (0.0 vs 0.4).

\begin{table}[ht]
\centering
\caption{\textbf{Model variants.} Validation performance at best checkpoint.}
\label{tab:val_comparison}
\small
\begin{tabular}{@{}lcccccc@{}}
\toprule
Variant & Ch & Strategy & Comp. & PDet & WCLD & PLoc \\
\midrule
A: dual\_head\_v1 & 2 & Baseline & 0.927 & 0.917 & 0.937 & 1.10 \\
B: robust\_no\_cd & 4 & 4-ch, no drop & 0.918 & 0.905 & 0.931 & 1.15 \\
\textbf{C: robust\_v1} & \textbf{4} & \textbf{4-ch + CCDrop} & \textbf{0.927} & \textbf{0.914} & \textbf{0.939} & \textbf{1.02} \\
\bottomrule
\end{tabular}
\end{table}

On clean data, A and C match at 0.927 composite, while B lags at 0.918 (Table~\ref{tab:val_comparison}). The strongest pole detection is on sparse Data 2 TX (PDet 0.990, Data 2 low). On synthetically misclassified data, the model detects 95.6\% of poles at 0.79\,px localisation.
\paragraph{Cross-domain generalization.}
We evaluate all three variants, with no retraining or threshold adjustment, on the public datasets in Table~\ref{tab:datasets}.

\begin{table}[ht]
\centering
\caption{\textbf{Cross-domain evaluation} (zero-shot, no retraining). Best per dataset in \textbf{bold}.}
\label{tab:opensource}
\small
\begin{tabular}{@{}llcccccc@{}}
\toprule
Dataset & Model & PDet & PLoc & WF1 & WCLD & WIoU & Comp. \\
\midrule
\multirow{3}{*}{\shortstack[l]{Toronto-3D\\(12--36\,ppm)}}
 & A: 2-ch baseline & \textbf{0.80} & 0.97 & \textbf{0.62} & 0.73 & \textbf{0.45} & \textbf{0.77} \\
 & B: 4-ch, no drop & 0.72 & 0.96 & \textbf{0.62} & \textbf{0.74} & \textbf{0.45} & 0.73 \\
 & C: 4-ch + CCDrop & 0.61 & \textbf{0.59} & 0.58 & 0.70 & 0.26 & 0.66 \\
\midrule
\multirow{3}{*}{\shortstack[l]{DALES\\(20--60\,ppm)}}
 & A: 2-ch baseline & 0.72 & 0.61 & 0.45 & 0.55 & 0.34 & 0.64 \\
 & B: 4-ch, no drop & \textbf{0.73} & 0.64 & \textbf{0.48} & \textbf{0.56} & \textbf{0.37} & \textbf{0.64} \\
 & C: 4-ch + CCDrop & 0.71 & \textbf{0.31} & \textbf{0.48} & 0.54 & 0.38 & 0.62 \\
\midrule
\multirow{3}{*}{\shortstack[l]{USGS\\(0.4--1.7\,ppm)}}
 & A: 2-ch baseline & \textbf{0.75} & 0.64 & 0.30 & 0.35 & 0.21 & 0.55 \\
 & B: 4-ch, no drop & 0.72 & 0.73 & 0.36 & 0.41 & 0.26 & 0.57 \\
 & C: 4-ch + CCDrop & \textbf{0.75} & \textbf{0.50} & \textbf{0.40} & \textbf{0.46} & \textbf{0.30} & \textbf{0.60} \\
\bottomrule
\end{tabular}
\end{table}

The results reveal a density-dependent tradeoff (Table~\ref{tab:opensource}). On dense data (Toronto-3D), A leads (composite 0.77, WIoU 0.45). On sparse data (USGS), C dominates (WIoU +43\% over baseline). On DALES, all three are within 0.02 composite. B balances both extremes. We analyse why in Section~\ref{sec:abl_channels}.

\subsubsection{Individual Wire Modelling}
\label{sec:wire_results}

We evaluate per-point wire assignment on 49 hand-labelled spans from 8 corridors across DALES (dense, 2--3 wires), USGS~3DEP (sparse) and Toronto~3D (double-circuit, 6--7 wires). The learned expert sees no real spans during training: it is trained exclusively on the 15,000 synthetic spans of Section~\ref{sec:synth}. We report Hungarian-matched accuracy in both point-weighted and mean per-scene variants.

\begin{table}[ht]
\centering
\caption{\textbf{Individual wire modelling accuracy (49 spans).} Hungarian-matched accuracy and MoE gate precision/recall. \emph{Consensus}: points where both experts agree.}
\label{tab:wire_results}
\small
\setlength{\tabcolsep}{4pt}
\begin{tabular}{@{}lcccc@{}}
\toprule
 & \multicolumn{2}{c}{Hungarian acc.} & \multicolumn{2}{c}{MoE gating} \\
\cmidrule(lr){2-3}\cmidrule(lr){4-5}
Method & Pt-wt & Per-scene & Recall & Precision \\
\midrule
Learned only      & 96.75\%          & 95.04\%          & 95.0\% & 95.0\% \\
Geometric only    & \textbf{99.95\%} & \textbf{98.96\%} & 99.0\% & 99.0\% \\
Consensus         & -              & -              & 79.5\% & \textbf{99.8\%} \\
\bottomrule
\end{tabular}
\end{table}

The geometric expert dominates on average (99.95\% vs 96.75\% pt-wt), but the two are not uniformly ranked. It excels on Toronto~3D double-circuit spans, where the straightened cross-section is exactly what HDBSCAN handles best (learned model: 85--92\%), while the learned model wins on the sparsest USGS span (0.35\,pts/m, 7 conductors), where HDBSCAN lacks support for stable clusters. The failure regimes are disjoint, making expert mixing profitable. Consensus filtering trades $\sim$20\,pp recall for 99.8\% precision - the right operating point, since Stage~3 catenary fitting only consumes the points the gate emits, making wrong metadata costlier than missing metadata.

\subsection{Qualitative Results}
\label{sec:qualitative}

\subsubsection{Topology Network}
\label{sec:qual_topo}

We show predictions across three regimes: dense well-classified (30\,ppm), sparse with degraded classification (3\,ppm), and unseen open-source ($<$1\,ppm, zero-shot).

\begin{figure*}[ht]
\centering
\includegraphics[width=0.46\textwidth]{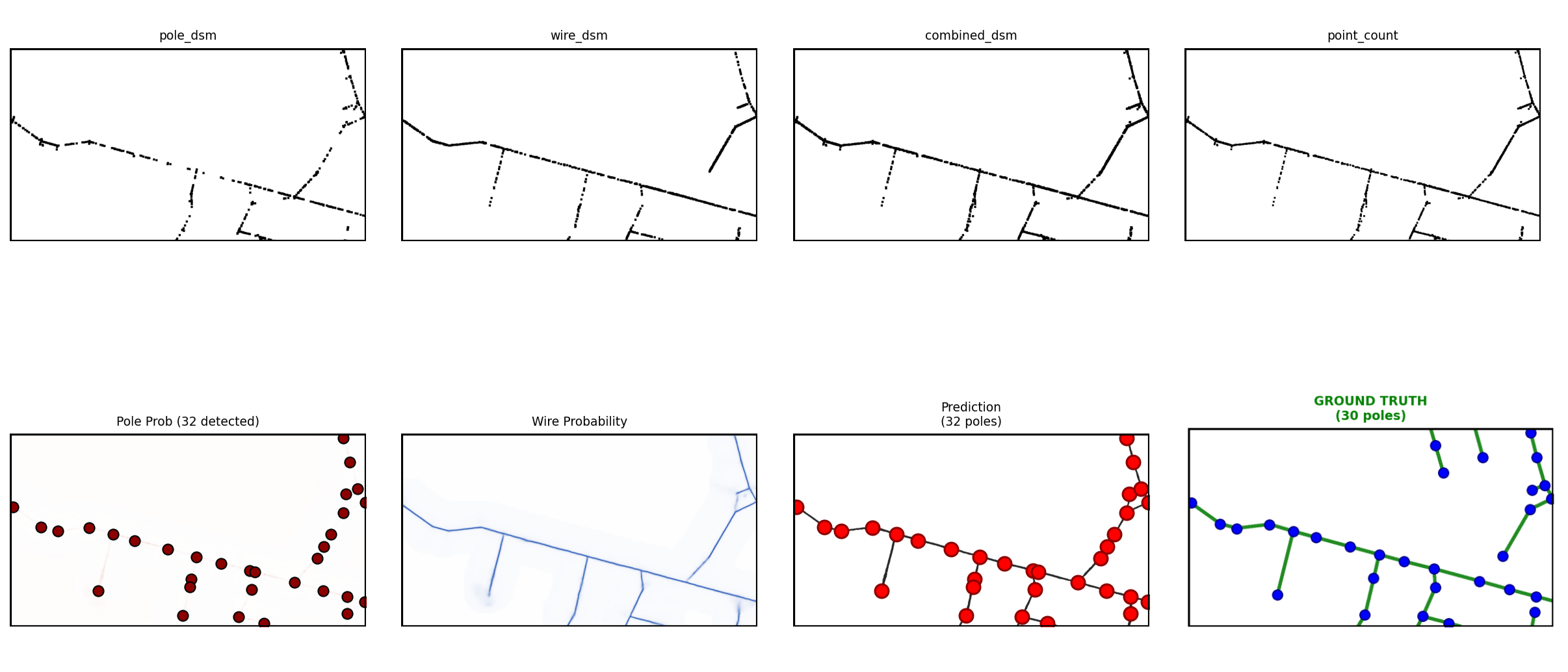}
\hfill
\includegraphics[width=0.46\textwidth]{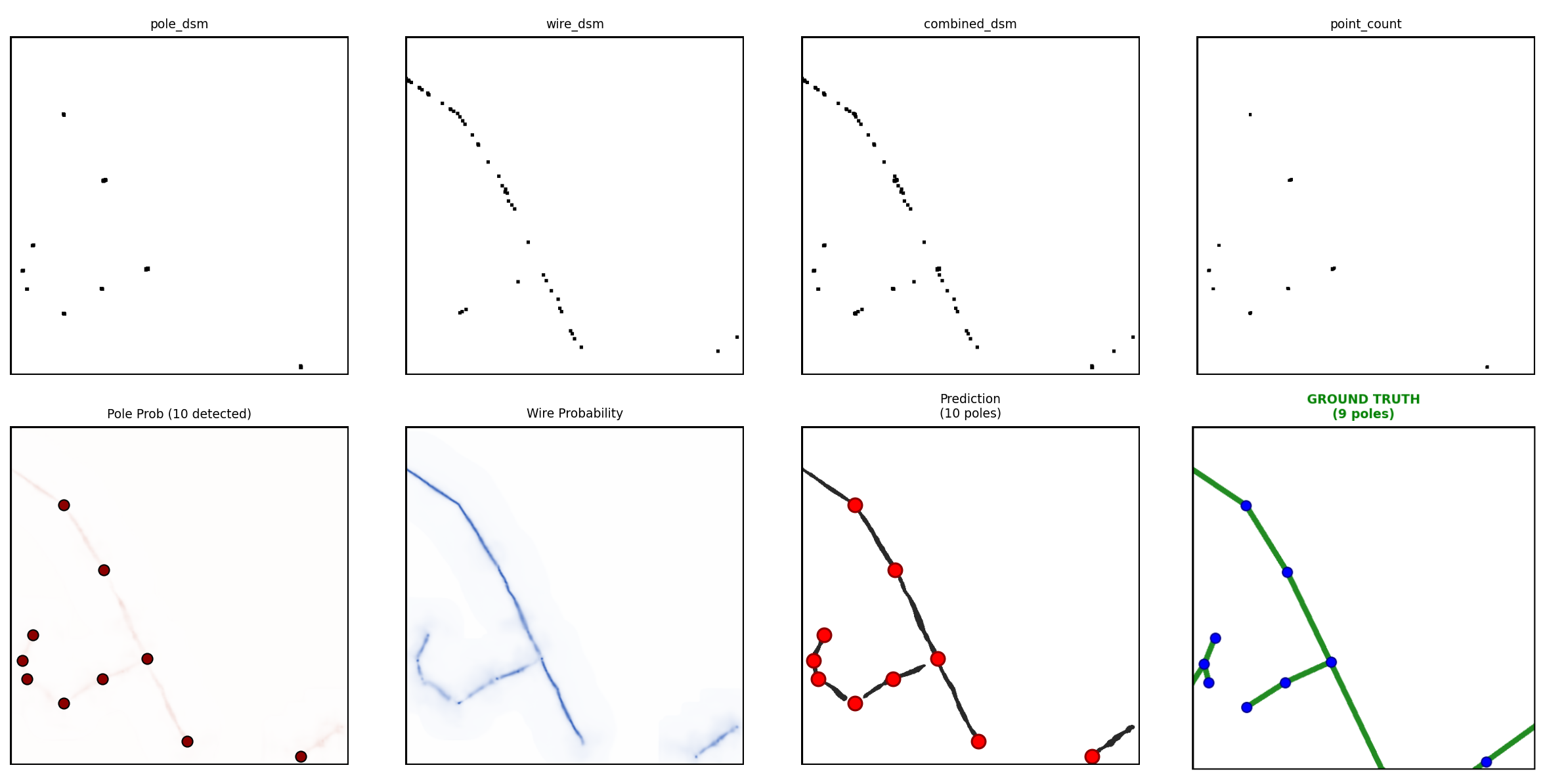}

{\scriptsize \hspace{0.23\textwidth}(a)\hfill(b)\hspace{0.23\textwidth}}

\caption{\textbf{Degraded classification and extreme sparsity.}
(a)~Bad classification, $<$3\,ppm. PDet 84\%, WIoU 0.60.
(b)~USGS, $<$1\,ppm, zero-shot. PDet 89\%, WIoU 0.40.}
\label{fig:qual_hard}
\end{figure*}

On well-classified dense data (Figure~\ref{fig:good_data_res}(a)), predictions closely match ground truth. On badly classified sparse data (Figure~\ref{fig:qual_hard}(a)), the class-dependent channels carry no useful separation, yet the model recovers 84\% of poles and WIoU 0.60 through the class-agnostic pathway. On unseen USGS data (Figure~\ref{fig:qual_hard}(b)), the model generalises zero-shot at $<$1\,ppm with 89\% PDet and WIoU 0.40, bounded by input signal rather than model capacity. Degradation is graceful across all regimes, unlike heuristic baselines which produce no output once classification drops.

\subsubsection{Individual Wire Modelling}
\label{sec:qual_wire}

\begin{figure*}[ht]
\centering
\includegraphics[width=0.70\linewidth]{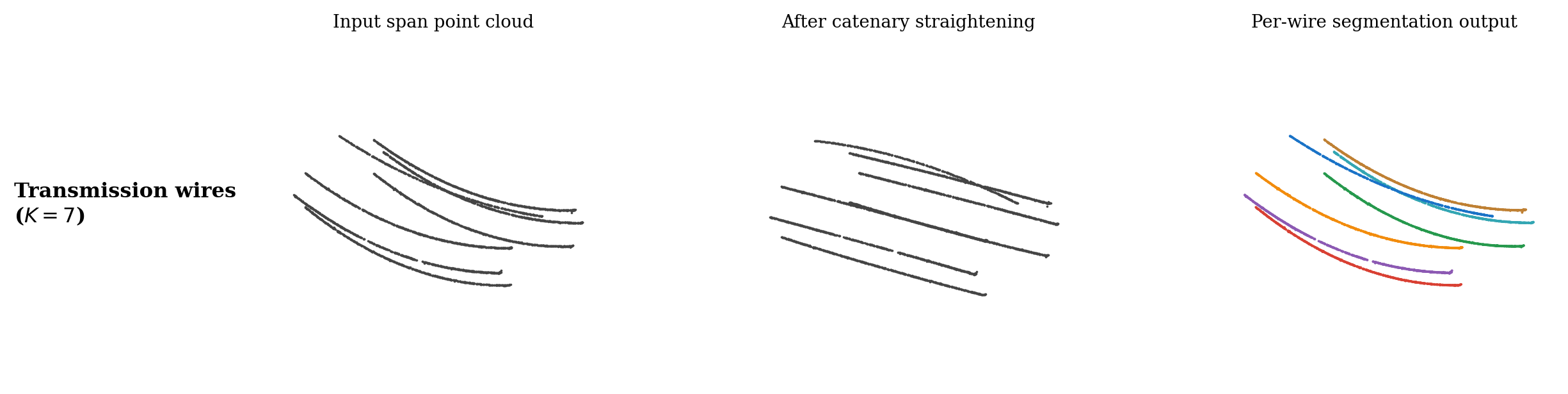}
\caption{\textbf{Individual wire modelling.} Left: raw span point cloud. Middle: after PCA alignment and catenary straightening. Right: per-point wire segmentation into $K$ conductors (one colour per wire id).}
\label{fig:wire_qualitative}
\end{figure*}

We show a representative wire separation output illustrating the full pipeline. (Figure~\ref{fig:wire_qualitative}).

The catenary straightening step is critical: raw span clouds exhibit several metres of sag that causes conductors to interleave at midspan, while the straightened view collapses them into a parallel bundle exposing the cross-section geometry both experts exploit. Disabling catenary straightening collapses the accuracy from 99.0\% to 71.4\% on Transmission lines.

\subsection{Per-Conductor Metadata Accuracy}
\label{sec:conductor_results}

For spans where both experts agree (Section~\ref{sec:moe}), we measure how accurately the fitted curves $\boldsymbol{\gamma}_k(s)$ reproduce the engineering attributes downstream tasks consume. Endpoint conductor heights achieve $12$\,cm MAE, constrained by pole locations and dense sampling near attachment points, with residual error from 1--2 outlier returns per pole. Mid-span sag is harder ($18$\,cm MAE): the lowest conductor portion is often sparsely sampled, and when no return lies there we use the lowest within a $5$\,m neighbourhood, sufficient for clearance and sag-compliance tasks.

%-------------------------
\section{Ablation Studies}
\label{sec:ablation_studies}

% We isolate the design choices central to the proposed pipeline.
\subsection{Heuristic Baseline Failure Analysis}
\label{sec:abl_heuristic}

The prevailing heuristic pipeline (DBSCAN pole clustering, wire corridor check, graph assembly) has two structural failure modes.

\textbf{Classification dependency} - DBSCAN requires separated pole-class points. When classification degrades, the pipeline silently produces zero output. Table~\ref{tab:heuristic_bounds} shows the projected heuristic bounds alongside our best model (variant C).

\begin{table}[ht]
\centering
\caption{\textbf{Heuristic projected bounds vs variant C.} Heuristic WF1 bounded by $\text{PDet}^2$.}
\label{tab:heuristic_bounds}
\small
\begin{tabular}{@{}lcccc@{}}
\toprule
Condition & \multicolumn{2}{c}{Heuristic (bound)} & \multicolumn{2}{c}{Ours (variant C)} \\
\cmidrule(lr){2-3} \cmidrule(lr){4-5}
 & PDet & WF1 & PDet & WF1 \\
\midrule
Dense, Partial Good Class (Data 1, 30\,ppm)     & $<$ .90 & $\leq$.81 & \textbf{.920} & \textbf{.807} \\
Sparse, Partial Good Class (Data 1, 3\,ppm)          & $<$.50   & $<$.25   & \textbf{.804} & \textbf{.813} \\
Bad cls (synth.)         & approx 0 & approx 0 & \textbf{.956} & \textbf{.796} \\
Dense TX (Data 2, 12\,ppm)  & $<$.95 & $\leq$.90 & .966 & .830 \\
\bottomrule
\end{tabular}
\end{table}

On clean dense data, the heuristic is expected to be competitive. But it offers no graceful degradation: on bad-cls data it produces zero output while variant C maintains PDet 0.956.

\textbf{Cascading pole errors} - Each span requires both endpoint poles. Wire checks inherit pole errors:
\begin{equation}
\text{Span recall} \leq \text{Pole recall}^2 .
\end{equation}
At 90\% pole recall, span recall is bounded at 81\%; at 50\% (sparse data), 25\%. Our dual-head architecture predicts poles and wires independently, eliminating this cascade. On the open-source datasets (Table~\ref{tab:opensource}), all three learned variants produce usable output without retraining, while the heuristic requires pole-class points in the LAS - USGS data often lacks utility classification, Toronto-3D uses a different class taxonomy, and DALES would require per-scene DBSCAN tuning.

\subsection{Input Channel Design}
\label{sec:abl_channels}

The density-dependent tradeoff in Tables~\ref{tab:val_comparison} and~\ref{tab:opensource} has a clear mechanism.

\textbf{Why extra channels alone hurt (A$\to$B)} - The class-dependent channels directly encode the prediction targets, providing a lower-loss shortcut. Without intervention, the encoder ignores the added class-agnostic channels, dropping composite from 0.927 to 0.918 (Table~\ref{tab:val_comparison}). Yet these channels carry real signal: on bad-cls data where A cannot operate, B achieves PDet 0.885. 
% (Table~\ref{tab:test_results}).

\textbf{Why CCDrop recovers and extends (B$\to$C)} - Zeroing channels 0--1 on 40\% of training samples removes the shortcut. Table~\ref{tab:ccdrop_ablation} isolates this effect.

\begin{table}[ht]
\centering
\caption{\textbf{ChannelDropout ablation} (B vs C, same data/architecture/schedule).}
\label{tab:ccdrop_ablation}
\small
\begin{tabular}{@{}lcccc@{}}
\toprule
& \multicolumn{2}{c}{Clean (Data 1 30\,ppm)} & \multicolumn{2}{c}{Degraded (Synth. bad cls)} \\
\cmidrule(lr){2-3} \cmidrule(lr){4-5}
Variant & PDet & WCLD & PDet & WCLD \\
\midrule
B: no dropout & .918 & .935 & .885 & .907 \\
\textbf{C: CCDrop} & \textbf{.920} & \textbf{.941} & \textbf{.956} & \textbf{.925} \\
\midrule
$\Delta$ & +.002 & +.006 & \textbf{+.071} & +.018 \\
\bottomrule
\end{tabular}
\end{table}

Negligible on clean data, +7.1\,pp on degraded: a robustness mechanism that costs nothing on the easy case. CCDrop also explains the localisation improvement (PLoc 1.15$\to$1.02\,px, Table~\ref{tab:val_comparison}): the point-count channel provides sharper pole peaks, and dropout forces the encoder to use it.

\textbf{Tradeoff} - On Toronto-3D (Table~\ref{tab:opensource}), CCDrop reduces PDet from 0.80 to 0.61: the encoder underweights reliable class-dependent channels. The model targets the regime where classification is unreliable; on reliably good data, A suffices.

\subsection{Why FPN over Plain Decoder}
\label{sec:abl_fpn}
Poles span 1--3\,px at 0.5\,m/px; wires extend 50--400\,px. The FPN maintains multi-resolution features $\mathbf{P}_l = \text{Conv}_{1\times1}(\mathbf{E}_l) + \text{Up}(\mathbf{P}_{l+1})$ for $l \in \{1,2,3,4\}$. The pole head uses high-resolution features ($\mathbf{P}_1$, $\mathbf{P}_2$), the wire head low-resolution ones ($\mathbf{P}_3$, $\mathbf{P}_4$) for span context. These conflicting scale demands collide in a plain decoder's single bottleneck, where one task's gradients degrade the scale the other needs; the FPN instead gives each head its own scale from a shared encoder at near-zero parameter cost.

%-------------------------
\section{Limitations}
\label{sec:limitations}

\textbf{Model selection} -No single variant dominates all regimes (Table~\ref{tab:opensource}). CCDrop (Section~\ref{sec:ccdrop}) makes Stage~1 robust to bad classification but not independent of it; on clean data (Toronto-3D), it reduces PDet from 0.80 to 0.61 by underweighting reliable channels.

\textbf{Density bounds} - At $<$1\,ppm (USGS), Stage~1 achieves only WIoU 0.30 (Figure~\ref{fig:qual_hard}(b)) as wire spans contain fewer than 5 returns. Stage~3 per-conductor metadata accuracy (Section~\ref{sec:conductor_results}) is similarly bounded by the LiDAR noise floor.

\textbf{Tile coverage} - When a wire exceeds tile, Stage~1 lacks pole-to-pole context and cannot resolve mid-span wire discontinuity (Section~\ref{sec:inference}). When bundle width is very large (wide TX), conductors rasterise as separate parallel lines rather than a single span; higher resolution brings them together but reduces tile coverage.

\textbf{Classification and metadata cascade} - Degraded classification reduces utility point density. Stage~1 compensates via the class-agnostic point-count channel, recovering topology through CCDrop (Table~\ref{tab:heuristic_bounds}). But Stage~2 wire separation (Section~\ref{sec:individual}) and Stage~3 catenary fitting (Section~\ref{sec:metadata}) require per-conductor point density that classification errors destroy. Topology is recoverable; per-wire metadata is not.

\section{Conclusion}
\label{sec:conclusion}

Converting an aerial LiDAR survey into a per-conductor asset record is a sequentially dependent problem: classification errors corrupt topology, broken topology hides spans, and unresolved spans yield mis-attributed metadata. Our framework breaks this cascade. Class-agnostic DSM channels and ClassificationChannelDropout decouple topology extraction from upstream label quality; a learned-plus-geometric mixture covers the disjoint failure regimes of conductor separation; and continuous catenary fits turn per-point labels into a queryable parametric representation. The result is a pipeline that operates over nearly three orders of magnitude in point density and remains accurate under both clean and corrupted classification, where heuristic baselines either need per-scene tuning or produce no output at all. Closing the remaining gap -- end-to-end learning from raw points, removing the rasterisation and span-cropping interfaces -- is the most direct route to extending the operating envelope further.

\bibliography{egbib}

@misc{Qi2017PointNetPP,
      title={PointNet++: Deep Hierarchical Feature Learning on Point Sets in a Metric Space}, 
      author={Charles R. Qi and Li Yi and Hao Su and Leonidas J. Guibas},
      year={2017},
      eprint={1706.02413},
      archivePrefix={arXiv},
      primaryClass={cs.CV},
      url={https://arxiv.org/abs/1706.02413}, 
}

@misc{Yue2026LitePT,
      title={LitePT: Lighter Yet Stronger Point Transformer}, 
      author={Yuanwen Yue and Damien Robert and Jianyuan Wang and Sunghwan Hong and Jan Dirk Wegner and Christian Rupprecht and Konrad Schindler},
      year={2026},
      eprint={2512.13689},
      archivePrefix={arXiv},
      primaryClass={cs.CV},
      url={https://arxiv.org/abs/2512.13689}, 
}

@misc{Zhou2019CenterNet,
      title={Objects as Points}, 
      author={Xingyi Zhou and Dequan Wang and Philipp Krähenbühl},
      year={2019},
      eprint={1904.07850},
      archivePrefix={arXiv},
      primaryClass={cs.CV},
      url={https://arxiv.org/abs/1904.07850}, 
}

@misc{Lin2017Focal,
      title={Focal Loss for Dense Object Detection}, 
      author={Tsung-Yi Lin and Priya Goyal and Ross Girshick and Kaiming He and Piotr Dollár},
      year={2018},
      eprint={1708.02002},
      archivePrefix={arXiv},
      primaryClass={cs.CV},
      url={https://arxiv.org/abs/1708.02002}, 
}

@inproceedings{Shit2021CLDice,
   title={clDice - a Novel Topology-Preserving Loss Function for Tubular Structure Segmentation},
   url={http://dx.doi.org/10.1109/CVPR46437.2021.01629},
   DOI={10.1109/cvpr46437.2021.01629},
   booktitle={2021 IEEE/CVF Conference on Computer Vision and Pattern Recognition (CVPR)},
   publisher={IEEE},
   author={Shit, Suprosanna and Paetzold, Johannes C. and Sekuboyina, Anjany and Ezhov, Ivan and Unger, Alexander and Zhylka, Andrey and Pluim, Josien P. W. and Bauer, Ulrich and Menze, Bjoern H.},
   year={2021},
   month=June, pages={16555–16564} }

@misc{berman2018lovaszsoftmaxlosstractablesurrogate,
      title={The Lov\'asz-Softmax loss: A tractable surrogate for the optimization of the intersection-over-union measure in neural networks}, 
      author={Maxim Berman and Amal Rannen Triki and Matthew B. Blaschko},
      year={2018},
      eprint={1705.08790},
      archivePrefix={arXiv},
      primaryClass={cs.CV},
      url={https://arxiv.org/abs/1705.08790}, 
}

@inproceedings{Ester1996DBSCAN,
author = {Ester, Martin and Kriegel, Hans-Peter and Sander, J\"{o}rg and Xu, Xiaowei},
title = {A density-based algorithm for discovering clusters in large spatial databases with noise},
year = {1996},
publisher = {AAAI Press},
booktitle = {Proceedings of the Second International Conference on Knowledge Discovery and Data Mining},
pages = {226–231},
location = {Portland, Oregon},
series = {KDD'96}
}

@article{Campello2015HDBSCAN,
author = {Campello, Ricardo J. G. B. and Moulavi, Davoud and Zimek, Arthur and Sander, J\"{o}rg},
title = {Hierarchical Density Estimates for Data Clustering, Visualization, and Outlier Detection},
year = {2015},
issue_date = {July 2015},
publisher = {Association for Computing Machinery},
address = {New York, NY, USA},
volume = {10},
number = {1},
issn = {1556-4681},
url = {https://doi.org/10.1145/2733381},
doi = {10.1145/2733381},
journal = {ACM Trans. Knowl. Discov. Data}
}

@article{Kuhn1955Hungarian,
  author  = {Kuhn, Harold W.},
  title   = {The {Hungarian} Method for the Assignment Problem},
  journal = {Naval Research Logistics Quarterly},
  volume  = {2},
  number  = {1--2},
  pages   = {83--97},
  year    = {1955}
}

@misc{Loshchilov2019AdamW,
      title={Decoupled Weight Decay Regularization}, 
      author={Ilya Loshchilov and Frank Hutter},
      year={2019},
      eprint={1711.05101},
      archivePrefix={arXiv},
      primaryClass={cs.LG},
      url={https://arxiv.org/abs/1711.05101}, 
}

@misc{Loshchilov2017SGDR,
      title={SGDR: Stochastic Gradient Descent with Warm Restarts}, 
      author={Ilya Loshchilov and Frank Hutter},
      year={2017},
      eprint={1608.03983},
      archivePrefix={arXiv},
      primaryClass={cs.LG},
      url={https://arxiv.org/abs/1608.03983}, 
}

@misc{Micikevicius2018Mixed,
      title={Mixed Precision Training}, 
      author={Paulius Micikevicius and Sharan Narang and Jonah Alben and Gregory Diamos and Erich Elsen and David Garcia and Boris Ginsburg and Michael Houston and Oleksii Kuchaiev and Ganesh Venkatesh and Hao Wu},
      year={2018},
      eprint={1710.03740},
      archivePrefix={arXiv},
      primaryClass={cs.AI},
      url={https://arxiv.org/abs/1710.03740}, 
}

@article{EMpowernet,
author = {Wang, Yifan and Li, Shenhong and Wang, Guofang and Jiang, Wanshou and Yan, Yijun and Sun, Jianwen},
year = {2025},
month = {09},
pages = {3318},
title = {Robust and Transferable Elevation-Aware Multi-Resolution Network for Semantic Segmentation of LiDAR Point Clouds in Powerline Corridors},
volume = {17},
journal = {Remote Sensing},
doi = {10.3390/rs17193318}
}

@article{uav_based,
author = {Bi, Xiaowei and Liu, Ye},
title = {Autonomous UAV-Based Power Line Inspection Using Lidar Point Clouds and Deep Learning for Fault Localization},
journal = {Journal of Circuits, Systems and Computers},
volume = {0},
number = {0},
pages = {2642001},
year = {0},
doi = {10.1142/S0218126626420016},
URL = { https://doi.org/10.1142/S0218126626420016},
eprint = { https://doi.org/10.1142/S0218126626420016}
}

@article{LEHTOMAKI2019102802,
title = {Power line mapping technique using all-terrain mobile laser scanning},
journal = {Automation in Construction},
volume = {105},
pages = {102802},
year = {2019},
issn = {0926-5805},
doi = {https://doi.org/10.1016/j.autcon.2019.03.023},
url = {https://www.sciencedirect.com/science/article/pii/S0926580518311993},
author = {Matti Lehtomäki and Antero Kukko and Leena Matikainen and Juha Hyyppä and Harri Kaartinen and Anttoni Jaakkola},

}

@Article{rs11131579,
AUTHOR = {Chen, Shichao and Wang, Cheng and Dai, Huayang and Zhang, Hebing and Pan, Feifei and Xi, Xiaohuan and Yan, Yueguan and Wang, Pu and Yang, Xuebo and Zhu, Xiaoxiao and Aben, Ardana},
TITLE = {Power Pylon Reconstruction Based on Abstract Template Structures Using Airborne LiDAR Data},
JOURNAL = {Remote Sensing},
VOLUME = {11},
YEAR = {2019},
NUMBER = {13},
ARTICLE-NUMBER = {1579},
URL = {https://www.mdpi.com/2072-4292/11/13/1579},
ISSN = {2072-4292},
DOI = {10.3390/rs11131579}
}

@article{Shen2024Review,
title = {A review and future directions of techniques for extracting powerlines and pylons from LiDAR point clouds},
journal = {International Journal of Applied Earth Observation and Geoinformation},
volume = {132},
pages = {104056},
year = {2024},
issn = {1569-8432},
doi = {https://doi.org/10.1016/j.jag.2024.104056},
url = {https://www.sciencedirect.com/science/article/pii/S1569843224004102},
author = {Yueqian Shen and Junjun Huang and Jinguo Wang and Jundi Jiang and Junxi Li and Vagner Ferreira},
}

@article{Shokri2019,
author = {Shokri, Danesh and Rastiveis, Heidar and Shams, Alireza and Sarasua, Wayne},
year = {2019},
month = {10},
pages = {1001-1007},
title = {UTILITY POLES EXTRACTION FROM MOBILE LIDAR DATA IN URBAN AREA BASED ON DENSITY INFORMATION},
volume = {XLII-4/W18},
journal = {The International Archives of the Photogrammetry, Remote Sensing and Spatial Information Sciences},
doi = {10.5194/isprs-archives-XLII-4-W18-1001-2019}
}

@inproceedings{Popovic2017,
author = {Popovic, Dragana and Jovanović, Dušan and Pajić, Vladimir and Sabo, Filip and Radovic, Jovana},
year = {2017},
month = {05},
pages = {},
title = {Semi-Automatic Classification of Power Lines by Using Airborne Lidar}
}

@article{Shokri2025, title={Pole-Shaped Object Extraction from LiDAR Point Clouds of Roads}, url={https://www.repository.cam.ac.uk/handle/1810/382213}, DOI={10.17863/CAM.117117}, publisher={International Association for Automation and Robotics in Construction (IAARC)}, author={Shokri, Danesh and Malihi, Shirin and Homayouni, Saeid and Larouche, Christian and Rastiveis, Heidar and Brilakis, Ioannis}, year={2025} }

@INPROCEEDINGS{Munir2019,
  author={Munir, Nosheen and Awrangjeb, Mohammad and Stantic, Bela},
  booktitle={2019 Digital Image Computing: Techniques and Applications (DICTA)}, 
  title={An Automated Method for Individual Wire Extraction from Power Line Corridor using LiDAR Data}, 
  year={2019},
  volume={},
  number={},
  pages={1-8},
  doi={10.1109/DICTA47822.2019.8946085}}

@article{Gaha2021,
author = {Gaha, Mohamed and Bourgeois, Michel and Jaafar, Wael and Fakhfekh, Jed and Ben Abderrazak, Jihene},
year = {2021},
month = {04},
pages = {85-97},
title = {A New Lidar-Based Approach for Poles and Distribution Lines Detection and Modelling},
volume = {11}
}

@misc{Varney2020DALES,
      title={DALES: A Large-scale Aerial LiDAR Data Set for Semantic Segmentation}, 
      author={Nina Varney and Vijayan K. Asari and Quinn Graehling},
      year={2020},
      eprint={2004.11985},
      archivePrefix={arXiv},
      primaryClass={cs.CV},
      url={https://arxiv.org/abs/2004.11985}, 
}

@inproceedings{Tan2020Toronto3D,
   title={Toronto-3D: A Large-scale Mobile LiDAR Dataset for Semantic Segmentation of Urban Roadways},
   url={http://dx.doi.org/10.1109/CVPRW50498.2020.00109},
   DOI={10.1109/cvprw50498.2020.00109},
   booktitle={2020 IEEE/CVF Conference on Computer Vision and Pattern Recognition Workshops (CVPRW)},
   publisher={IEEE},
   author={Tan, Weikai and Qin, Nannan and Ma, Lingfei and Li, Ying and Du, Jing and Cai, Guorong and Yang, Ke and Li, Jonathan},
   year={2020},
   month=June, pages={797–806} }

@misc{USGS3DEP,
  author       = {{U.S. Geological Survey}},
  title        = {{3D} Elevation Program ({3DEP}) {LiDAR} Point Cloud},
  howpublished = {\url{https://www.usgs.gov/3d-elevation-program}}
}

\end{document}